\documentclass{article}

\usepackage{amsmath}
\usepackage{arxiv}
\usepackage[utf8]{inputenc} 
\usepackage[T1]{fontenc}    
\usepackage{hyperref}       
\usepackage{url}            
\usepackage{booktabs}       
\usepackage{amsfonts}       
\usepackage{nicefrac}       
\usepackage{microtype}      
\usepackage{graphicx}
\usepackage{multirow}
\usepackage[section]{placeins}

\graphicspath{ {./images/} }

\title{Frequency and Structure Analysis of Black-Box Adversarial Perturbations for Object Detection}

\author{
School of Cybersecurity, Korea University\\
Hacking and Countermeasure Research Lab\\[0.5em]
(Gang Min Kim, Jeonghyun Sim, Min Geun Song, Sangbeom Park, Woonmin Kim, SeongBean Park, Huy Kang Kim)\\[1em]
}

\begin{document}
\maketitle
\begin{abstract}

Adversarial perturbations against object detectors are commonly described as high-frequency noise, yet this claim is rarely quantified, and prior analyses measure the adversarial image rather than the perturbation. We analyze five black-box attacks on object detection: two score-based query attacks (Square Attack and Parallel Rectangle Flip Attack (PRFA)), two transfer-based attacks (TOG and procedural noise), and one decision-based attack (HopSkipJump). Each attack is evaluated at two distortion levels, with three white-box attacks as a reference, totaling 12,500 clean and adversarial image pairs from COCO val2017. We compute all statistics on $\delta = x_{adv} - x$, which cancels the $1/f$ spectral statistics of natural images, and describe each perturbation along radial, angular, spatial, and phase axes, using a JPEG re-encoding noise floor and synthetic perturbations as controls. First, radial statistics such as spectral centroid and high-frequency energy ratio discriminate poorly, whereas orientation anisotropy and high-frequency phase preservation separate the attacks far better. Second, for every attack, the lower-distortion setting contains more high-frequency content. Third, decomposing $\delta$ into a shared template and an image-specific residual groups the conditions by template reuse, not by the transfer-based versus query-based taxonomy. Strong Square, a per-image query attack, has the largest template share (41\%), whereas procedural noise, a nominally universal family, has 4 to 5\%. For PRFA and procedural noise, the per-image cosine between the two settings shows that the higher-distortion setting replaces the perturbation pattern rather than scaling it.

\end{abstract}


\section{Introduction}
Adversarial examples remain a major concern for object detection systems
deployed in autonomous driving and surveillance~\cite{redmon2016you,
goodfellow2014explaining}. A large body of defense work assumes that
adversarial perturbations are high-frequency and can therefore be removed by
low-pass filtering, compression, or denoising~\cite{guo2017countering,
xie2017mitigating, meng2017magnet, liao2018defense}. Yin \textit{et al}.~\cite{yin2019fourier}
showed that this assumption holds only for certain model-attack pairs, and
Guo \textit{et al}.~\cite{guo2018low} demonstrated that attacks restricted
to a low-frequency subspace are also effective. Whether a perturbation is
high-frequency therefore depends on the attack, and this property should be
measured rather than assumed.

In this work, we analyze a fixed set of adversarial images that covers five
black-box attacks across three threat models, each at two distortion levels.
We then identify which signal properties distinguish these attacks. We make no
claims about attack success rate or defense performance. Our analysis treats
the perturbation purely as a signal.

Our methodology follows three design principles.

\textbf{Analysis on $\delta$ instead of $x_{adv}$.} The spectrum of an
adversarial image is dominated by the $1/f$ statistics of the underlying scene.
Because these statistics are shared by the clean and adversarial images, they
cancel out in the difference. All descriptors in this work are therefore
computed on
\begin{equation}
\delta = x_{adv} - x_{\text{clean}}
\end{equation}
in floating-point precision. Before computing any spectral shape statistic, we
remove the DC component, which corresponds to a global color shift. This keeps
a global tint from being mistaken for low-frequency content.

\textbf{Controls for every claim.} The adversarial images were not all saved at
the same JPEG quality.
Quantization error is broadband and concentrated at high frequencies. As a
result, a setting saved at lower JPEG quality artificially inflates the exact
statistics we study. To account for this, we re-encode the clean image with the
quantization table of each setting and apply the same set of metrics to the
result. This yields a per-setting noise floor for every metric.

\textbf{Metric validation before use.} With approximately 150 descriptors, the
risk of misinterpretation is high. For example, the claim that a high axial
ratio indicates axis-aligned structure remains an untested assumption about the
implementation until it is verified. We therefore construct ten synthetic
perturbations with known frequency, orientation, sparsity, and spatial location,
add them to real images, and verify that each metric reaches its expected
extreme value.

\section{Related Work}

\subsection{Frequency Analysis of Adversarial Perturbations}
Yin \textit{et al}.~\cite{yin2019fourier} analyzed model robustness in the
Fourier domain. They found that naturally trained models are most sensitive to
high-frequency corruptions, whereas adversarially trained and data-augmented
models shift their sensitivity toward lower frequencies. Guo \textit{et
al}.~\cite{guo2018low} restricted black-box attacks to a low-frequency
subspace and improved query efficiency, which shows that high-frequency content
is not necessary for a successful attack. Whether adversarial perturbations are
high-frequency therefore depends on the specific attack and model rather than
being a general property. Our work provides this measurement for a concrete set
of attacks against object detectors.

\subsection{Adversarial Attacks on Object Detection}
Our analysis focuses on black-box attacks.
Square Attack~\cite{andriushchenko2020square} is a score-based black-box attack
that performs random search over localized square-shaped updates at the
boundary of the $\ell_\infty$ ball. Parallel Rectangle Flip Attack
(PRFA)~\cite{liang2022parallel} is designed for object detection. It restricts
the search space based on the observation that effective perturbations
concentrate near object contours and critical points, and it applies horizontal
and vertical flips to rectangular patches in parallel.
HopSkipJump~\cite{chen2020hopskipjumpattack} is a decision-based attack that
estimates the gradient direction at the decision boundary using only
hard-label outputs and iteratively reduces the distance between the adversarial
and original inputs. TOG~\cite{chow2020adversarial} attacks the objectness
gradient of real-time detectors and includes a universal variant in which a
single perturbation is optimized over an entire dataset. Procedural noise
attacks~\cite{co2019procedural} use Perlin and Gabor noise~\cite{perlin1985image}
as a low-dimensional, model-agnostic parameterization of universal
perturbations. As a white-box reference group, we include
PGD~\cite{madry2017towards}, APGD~\cite{croce2020reliable}, and DI-MI-FGSM,
which combines momentum~\cite{dong2018boosting} with input
diversity~\cite{xie2019improving}.

\subsection{Frequency-Domain and Perceptual Metrics}
We analyze each attack in the frequency domain. For each adversarial image, we
compute the residual between the clean and adversarial inputs. We then apply a
2D discrete Fourier transform to the residual and split the spectrum into low-
and high-frequency bands using a radial cutoff. Comparing the energy in each
band indicates whether a given attack and model are dominated by high- or
low-frequency components.

We also evaluate the perceptual visibility of each perturbation using
SSIM~\cite{wang2004image}, its multi-scale extension
MS-SSIM~\cite{wang2003multiscale}, LPIPS~\cite{zhang2018unreasonable},
GMSD~\cite{xue2014gradient}, and FSIM~\cite{zhang2011fsim}. FSIM and several of
our structural descriptors are based on phase congruency~\cite{kovesi1999image}.
Phase congruency detects image structure at locations where Fourier components
are in phase, rather than relying on gradient magnitude, and is therefore
largely invariant to contrast. This property is important in our setting. An
attack that only increases local contrast inflates a Sobel edge map without
introducing new structure, whereas a contrast-invariant measure is not affected.

\section{Data and Attack Taxonomy}

All images are the driving-relevant subset of COCO~\cite{lin2014microsoft}
(\texttt{val2017}, ten classes: person, bicycle, car, motorcycle, truck, bus,
traffic light, fire hydrant, stop sign, parking meter). Table~\ref{tab:taxonomy}
lists the thirteen conditions. Folder labels \emph{weak} and \emph{strong} refer
to measured distortion relative to the clean image, not to an attack parameter;
Section~\ref{sec:strength} tests whether the labels are justified.

\begin{table}[h]
\centering
\caption{Conditions analysed. $n$ is the number of image pairs. White-box
attacks have no weak/strong pair and are used only as a reference group.}
\begin{tabular}{llcc}
\toprule
Threat model & Attack & $n$ (weak) & $n$ (strong) \\
\midrule
\multirow{2}{*}{Score-based query} & Square~\cite{andriushchenko2020square} & 999 & 640 \\
                                   & PRFA~\cite{liang2022parallel} & 999 & 999 \\
\midrule
\multirow{2}{*}{Transfer-based}    & TOG~\cite{chow2020adversarial} & 999 & 999 \\
                                   & Procedural~\cite{co2019procedural} & 999 & 999 \\
\midrule
Decision-based query               & HopSkipJump~\cite{chen2020hopskipjumpattack} & 999 & 871 \\
\midrule
\multirow{3}{*}{White-box (reference)} & PGD~\cite{madry2017towards} & \multicolumn{2}{c}{999} \\
                                       & APGD~\cite{croce2020reliable} & \multicolumn{2}{c}{999} \\
                                       & DI-MI-FGSM~\cite{dong2018boosting, xie2019improving} & \multicolumn{2}{c}{999} \\
\bottomrule
\end{tabular}
\label{tab:taxonomy}
\end{table}

\begin{figure}[h]
\centering
\includegraphics[width=\linewidth]{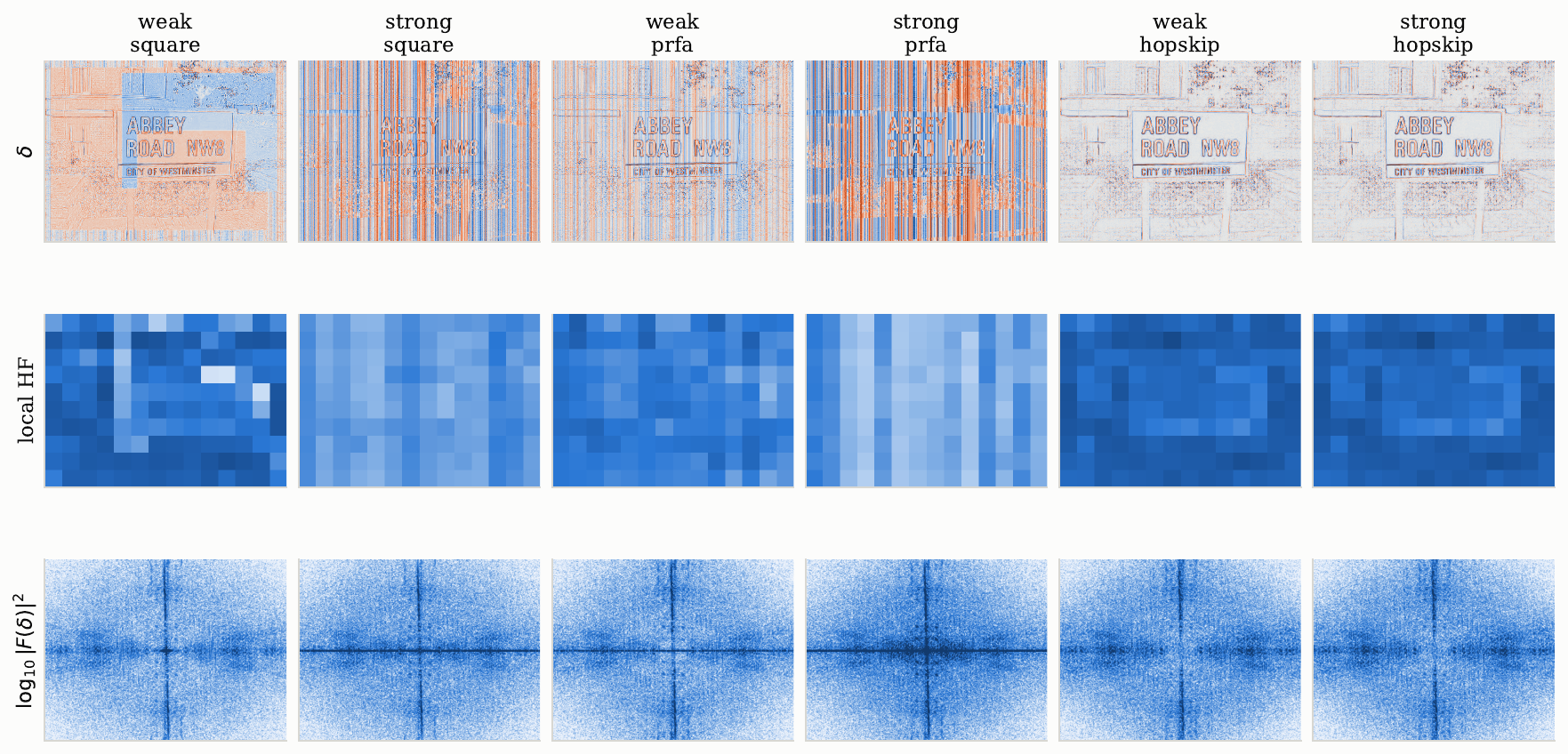}
\caption{One clean image under all conditions. Top: $\delta$
(luminance), scaled per panel to its own 99th percentile. Middle: local
high-frequency ratio computed in $64\times64$ windows. Bottom:
$\log_{10}|\mathcal{F}(\delta)|^2$, sharing one colour scale across panels. The
exemplar was fixed by a rule declared before any metric was computed.}
\label{fig:exemplars}
\end{figure}

Figure~\ref{fig:exemplars} shows, for one clean image held fixed before any
result was inspected, the perturbation, its local high-frequency map and its log
power spectrum under every condition. Several of the quantitative findings below
are already visible here: the vertical striping of Square and PRFA, the
near-empty perturbation of weak TOG, and the centre-concentrated spectrum of
strong procedural noise.

\begin{figure}[!htbp]
\centering
\includegraphics[width=\linewidth]{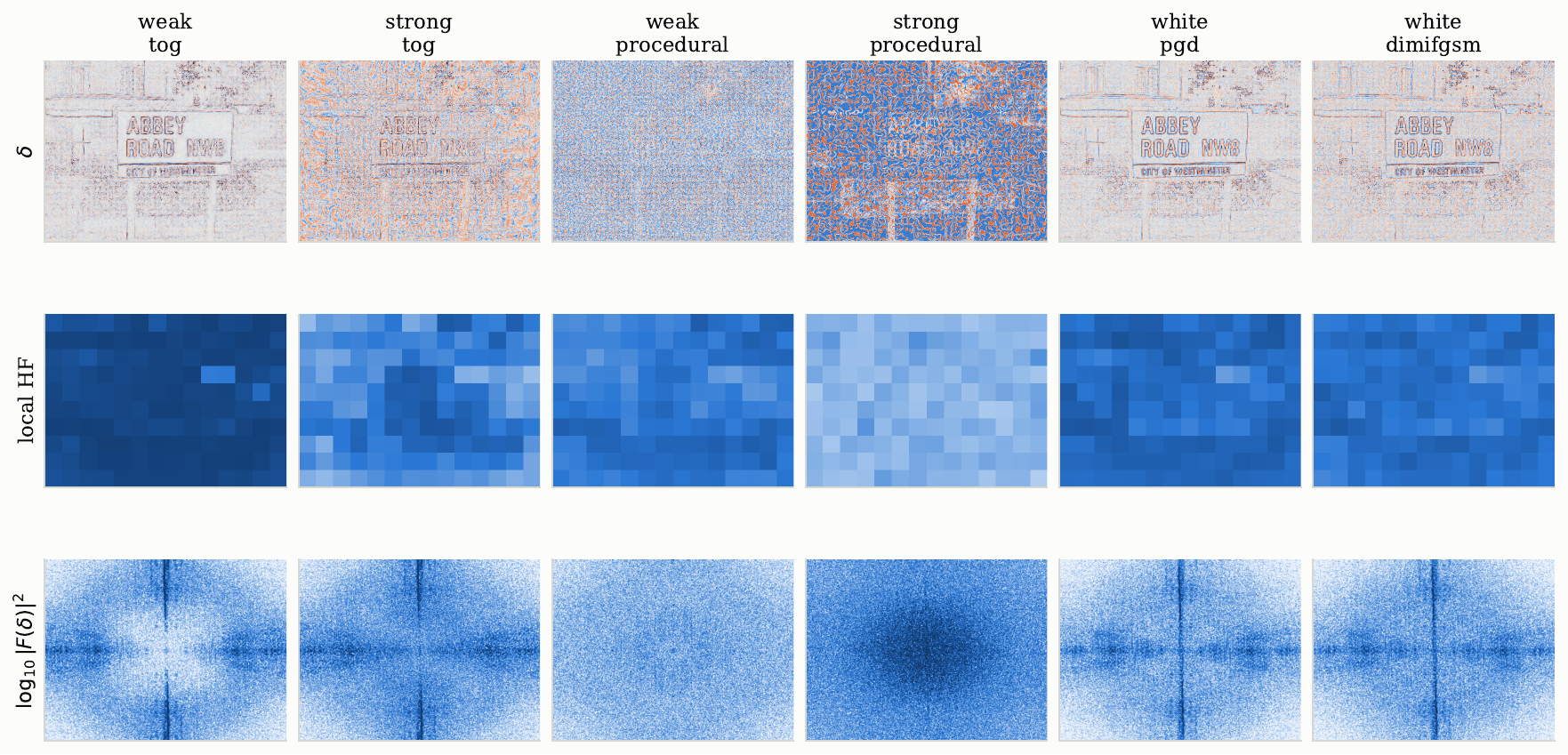}
\caption{The same image and the same three views under the transfer-based
attacks and the white-box reference.}
\label{fig:exemplars_transfer}
\end{figure}

\section{Method}

\subsection{Analysis Overview}
Each adversarial image is paired with its clean source, and all descriptors operate on the residual $\delta$.
A two-dimensional discrete Fourier transform of the residual yields its spectrum.
Spectral descriptors (radial, angular, and phase) summarize this spectrum, whereas spatial descriptors act directly in the image domain (Section~\ref{sec:axes}).
Perceptual distortion is measured with SSIM~\cite{wang2004image}, MS-SSIM~\cite{wang2003multiscale}, LPIPS~\cite{zhang2018unreasonable}, GMSD~\cite{xue2014gradient}, and FSIM~\cite{zhang2011fsim}.
FSIM and several of the structural descriptors build on phase congruency~\cite{kovesi1999image}.
Phase congruency locates image structure where Fourier components are in phase rather than where the gradient is large, and is therefore largely invariant to contrast.
This property matters here because an attack that only raises local contrast inflates a Sobel edge map without creating new structure, whereas a contrast-invariant measure is less sensitive to such changes.

\subsection{Four Descriptor Axes}
\label{sec:axes}
Frequency is normalized along each axis by that axis's Nyquist rate, so that $r=\sqrt{u^2+v^2}$ with $u,v \in [-1,1]$.
Images retain their native resolution, and all radial curves share a common $r$ grid.
The bands are $\text{LF}: r<0.25$, $\text{MF}: 0.25 \le r < 0.5$, and $\text{HF}: r \ge 0.5$.

\textbf{Radial.}
The radially averaged power spectrum and its summary statistics: centroid and spread, roll-off radii $r_{50}/r_{85}/r_{95}$, band shares, log--log slope, band entropy, flatness, and peak prominence relative to the curve's own smoothed baseline.

\textbf{Angular.}
Power integrated over orientation sectors and its summary statistics: axial resultant length, axial energy ratio (energy within $\pm10^\circ$ of the horizontal or vertical axis versus the rest), dominant orientation, and angular entropy, each computed overall and within each band.
An oriented stripe pattern in the image plane produces spectral energy \emph{perpendicular} to the stripes, and its image-plane counterpart is the structure tensor coherence.

\textbf{Spatial.}
Norms ($\ell_0$ to $\ell_\infty$), total variation and its amplitude-normalized form $\mathrm{TV}/\ell_1$, energy-concentration measures (top-$k\%$ shares, Gini, participation ratio), connected-component and run-length statistics, $8\times8$ blockiness, edge lift $P(\text{edge}\mid\text{large }|\delta|)/P(\text{edge})$, and object-conditioned energy densities inside object boxes, in a boundary ring, and in the background.

\textbf{Phase.}
Cross-power-spectrum phase residual per band, Welch-averaged magnitude-squared coherence, phase-congruency map difference with separate ``structure preserved'' and ``structure invented'' terms, and phase correlation.

A three-level Haar wavelet decomposition and windowed-FFT local frequency maps complete the set.
On a fixed subsample of images, wavelet packets, a \texttt{db2} basis-sensitivity check, two-dimensional autocorrelation, and the cepstrum are also computed.

\subsection{Controls}

\textbf{Codec floor.}
The luminance quantization tables in the JPEG headers give a median quantization step of 4.56 for the clean reference.
The Square, PRFA, HopSkipJump, and white-box conditions share a step of 5.77, and the TOG and procedural conditions a step of 29.0.
Each clean image is therefore re-encoded with the quantization table and chroma subsampling of its condition, and the same descriptors are computed on the pair $(\,x,\ \mathrm{JPEG}_q(x)\,)$.
The result is the value each metric takes when only the codec has acted.

\textbf{Synthetic positive controls.}
We add ten perturbations with known properties to real clean images: pure tones and noise (a low-frequency sinusoid, white noise, a 2-px checkerboard), oriented patterns (Gabor at $0^\circ$ and $45^\circ$), localized or sparse structure (an axis-aligned patch, 1\% sparse pixels, edge-masked noise), and color-only changes (a DC offset, a chroma-only perturbation).
All ten are normalized to equal RMS so that the comparison concerns shape rather than amplitude.
Twenty-three assertions are then checked automatically, for example that the sinusoid attains the minimum spectral centroid and the horizontal Gabor the maximum axial ratio, and all twenty-three pass.
Six of the initial assertions were revised after inspection showed that their expected outcomes, rather than the metric implementations, were incorrect.

\subsection{Statistics}

Because every condition is applied to the same clean images, rows are not independent across conditions.
Confidence intervals therefore come from a cluster bootstrap that resamples image identifiers with replacement (4{,}000 resamples for scalar summaries, 1{,}000 for curve bands).
The two conditions of each attack are compared with paired Wilcoxon signed-rank tests and sign-flip permutation.
Each test is reported with the superiority probability $P(\text{strong more distorted than weak})$ and the rank-biserial effect size, under Benjamini--Hochberg FDR correction~\cite{benjamini1995controlling} across all (attack, metric) tests.
The Friedman test on the images common to every condition compares all conditions at once.
Because each threat-model family contains only one or two attacks, family-level values average attacks rather than images and are labeled exploratory.


\section{Results}

\subsection{Distortion Calibration}

\begin{figure}[!htbp]
\centering
\includegraphics[width=0.9\linewidth]{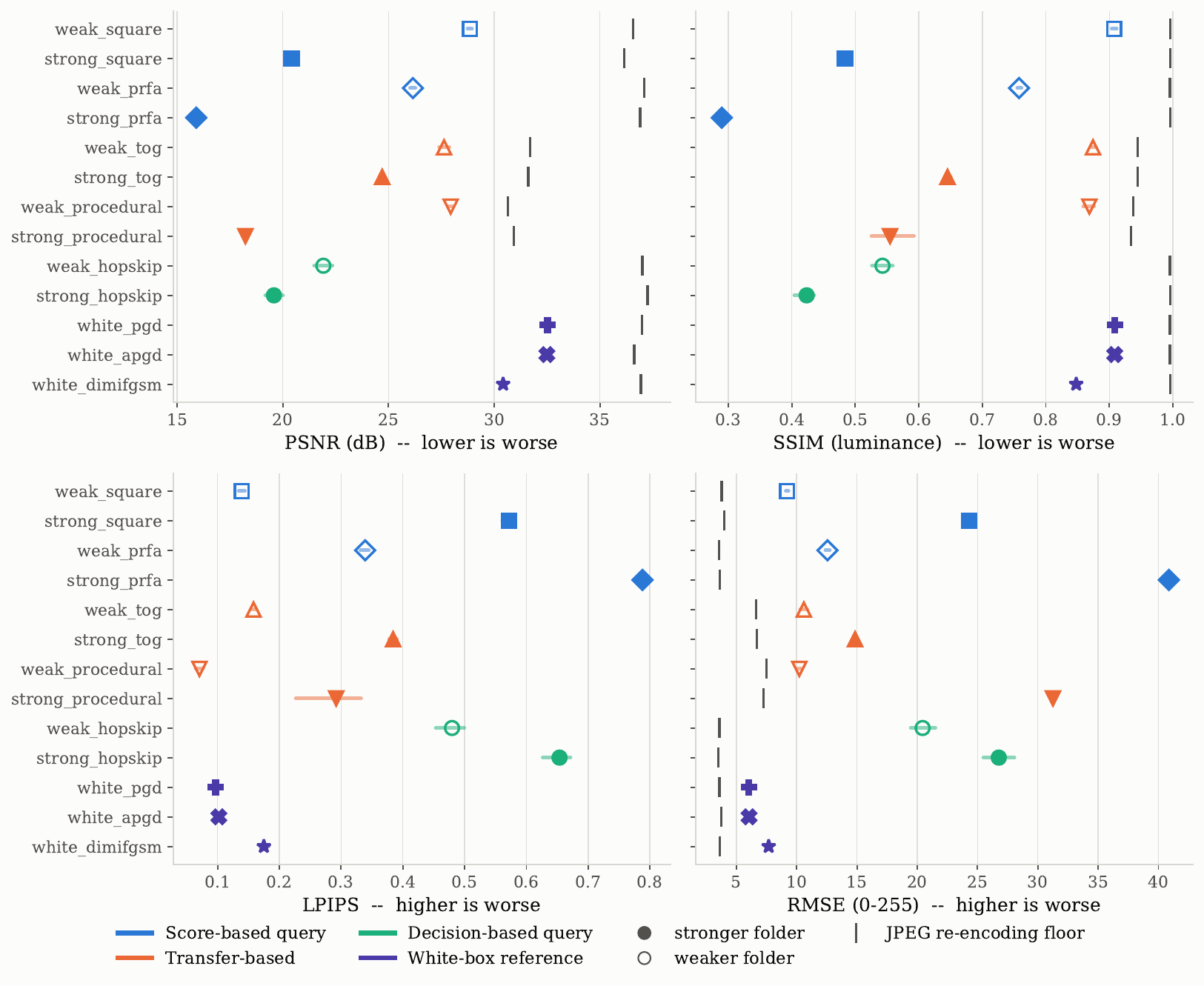}
\caption{Perceptual distortion by condition with cluster-bootstrap 95\% confidence
intervals. The vertical bar marks that condition's JPEG re-encoding floor.}
\label{fig:distortion}
\end{figure}

Figure~\ref{fig:distortion} places each condition on four distortion axes with its codec floor marked.
The Spearman rank correlation between LPIPS scores computed with the AlexNet and VGG backbones is $\rho_s=0.966$, indicating that the perceptual ordering of conditions is robust to the choice of backbone.
PSNR ranges from 32.5\,dB (white-box PGD) to 15.9\,dB (strong PRFA).
Strong procedural noise has the second-highest RMSE (31.3) but an intermediate LPIPS (0.29). Its amplitude is therefore large relative to its perceptual distortion, which is consistent with its structured low-frequency content.

\subsection{Radial Axis: Lower-Distortion Conditions Have Higher Spectral Centroids}

\begin{figure}[!htbp]
\centering
\includegraphics[width=0.8\linewidth]{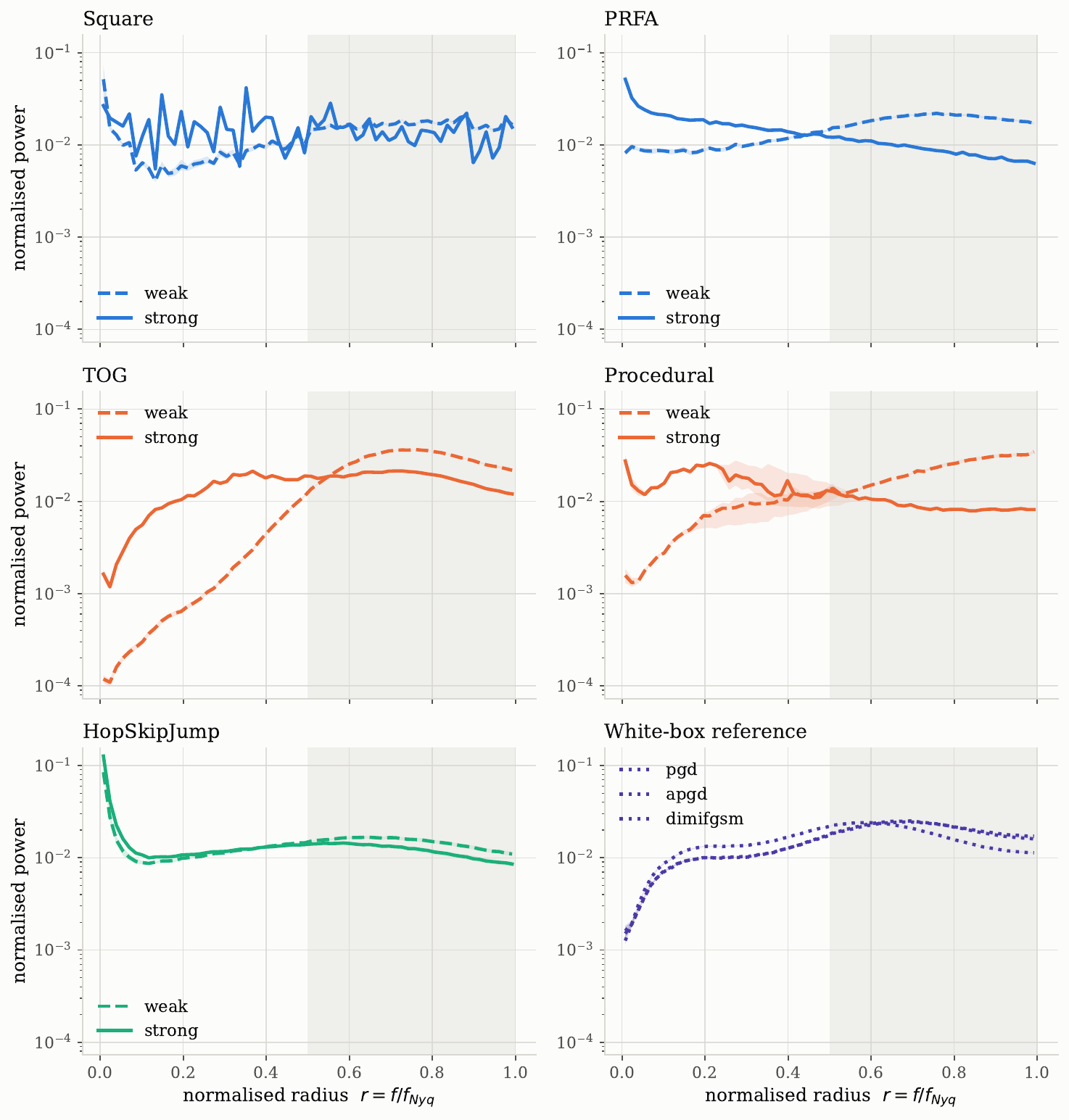}
\caption{Radial power spectrum of $\delta$, normalised by each image's own total
power so that the panels compare spectral \emph{shape}. Solid = strong-labelled
condition, dashed = weak-labelled. The shaded region is the HF band $r\ge0.5$. Curves are medians with
95\% bootstrap intervals.}
\label{fig:rapsd}
\end{figure}

\begin{figure}[!htbp]
\centering
\includegraphics[width=0.8\linewidth]{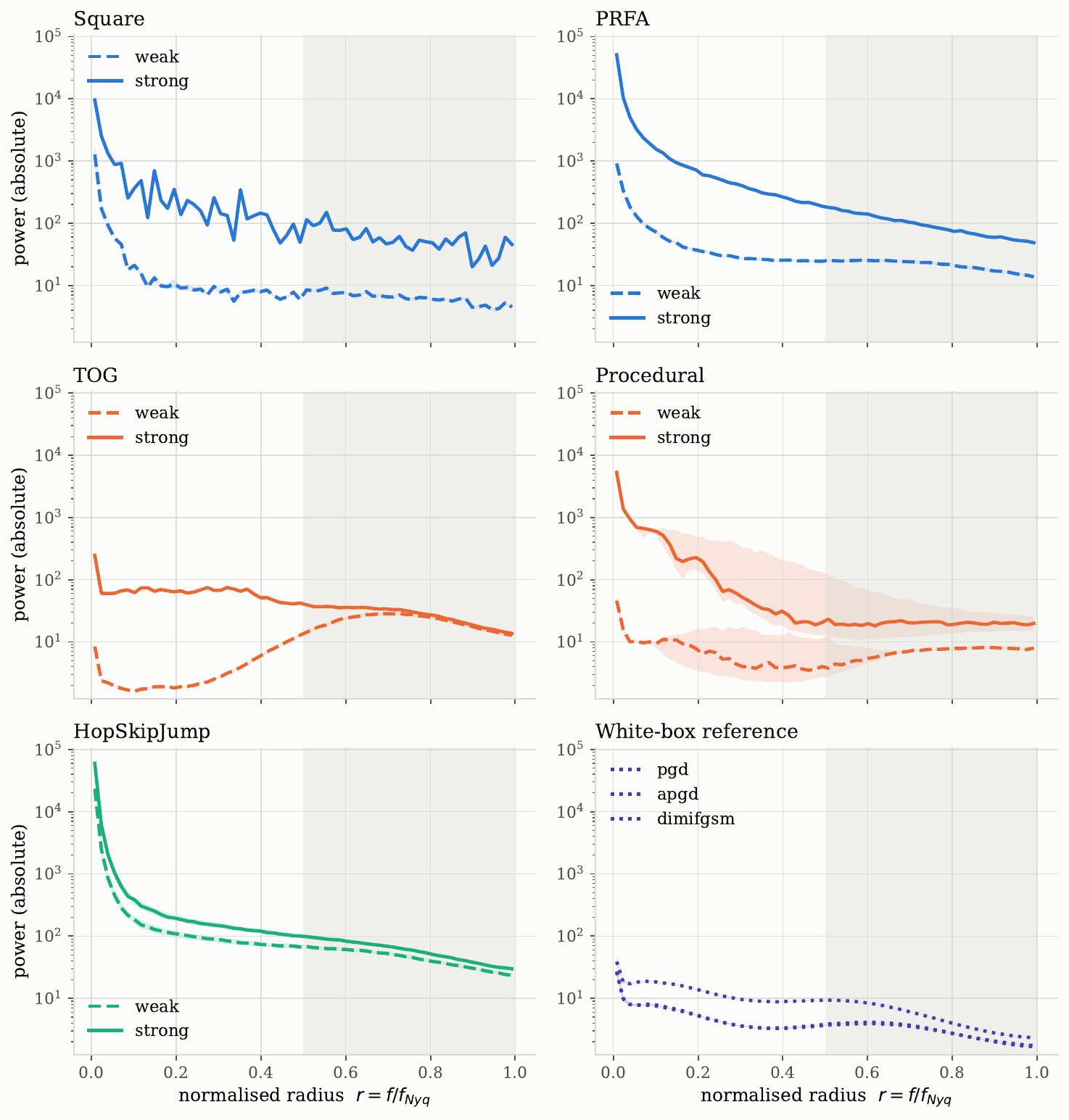}
\caption{The same panels in absolute power, which separates a change of spectral
shape from a change of amplitude.}
\label{fig:rapsd_abs}
\end{figure}

Table~\ref{tab:radial} reports the radial fingerprint.
In all five weak/strong pairs the lower-distortion condition has the higher spectral centroid and the higher high-frequency share.
The higher-distortion conditions generally contain perturbations of larger amplitude and coarser spatial scale.
Figure~\ref{fig:rapsd} shows the corresponding spectra as small multiples.
The crossover between the two conditions is visible within each pair, and weak TOG is the only condition whose radial power \emph{increases} monotonically with frequency.
Figure~\ref{fig:rapsd_abs} shows the same spectra in absolute power.

\begin{table}[!htbp]
\centering
\caption{Radial fingerprint of $\delta$ (median over image pairs). Bands are
LF $r<0.25$, HF $r\ge0.5$. Flatness is 1 for a white spectrum.}
\begin{tabular}{lccccc}
\toprule
Condition & centroid & $r_{50}$ & LF & HF & flatness \\
\midrule
weak\_square      & 0.549 & 0.577 & 0.215 & 0.582 & 0.227 \\
strong\_square    & 0.477 & 0.467 & 0.276 & 0.474 & 0.301 \\
weak\_prfa        & 0.610 & 0.644 & 0.151 & 0.661 & 0.547 \\
strong\_prfa      & 0.376 & 0.325 & 0.410 & 0.321 & 0.169 \\
weak\_tog         & 0.753 & 0.754 & 0.006 & 0.927 & 0.627 \\
strong\_tog       & 0.584 & 0.596 & 0.110 & 0.611 & 0.821 \\
weak\_procedural  & 0.758 & 0.814 & 0.063 & 0.791 & 0.772 \\
strong\_procedural& 0.441 & 0.370 & 0.299 & 0.343 & 0.282 \\
weak\_hopskip     & 0.498 & 0.511 & 0.270 & 0.511 & 0.152 \\
strong\_hopskip   & 0.421 & 0.402 & 0.372 & 0.415 & 0.100 \\
\midrule
white\_pgd        & 0.648 & 0.665 & 0.108 & 0.708 & 0.876 \\
white\_apgd       & 0.640 & 0.656 & 0.109 & 0.705 & 0.870 \\
white\_dimifgsm   & 0.578 & 0.576 & 0.141 & 0.609 & 0.811 \\
\bottomrule
\end{tabular}
\label{tab:radial}
\end{table}

\subsection{Angular Descriptors Provide Strong Attack Separation}

\begin{figure}[!htbp]
\centering
\includegraphics[width=0.6\linewidth]{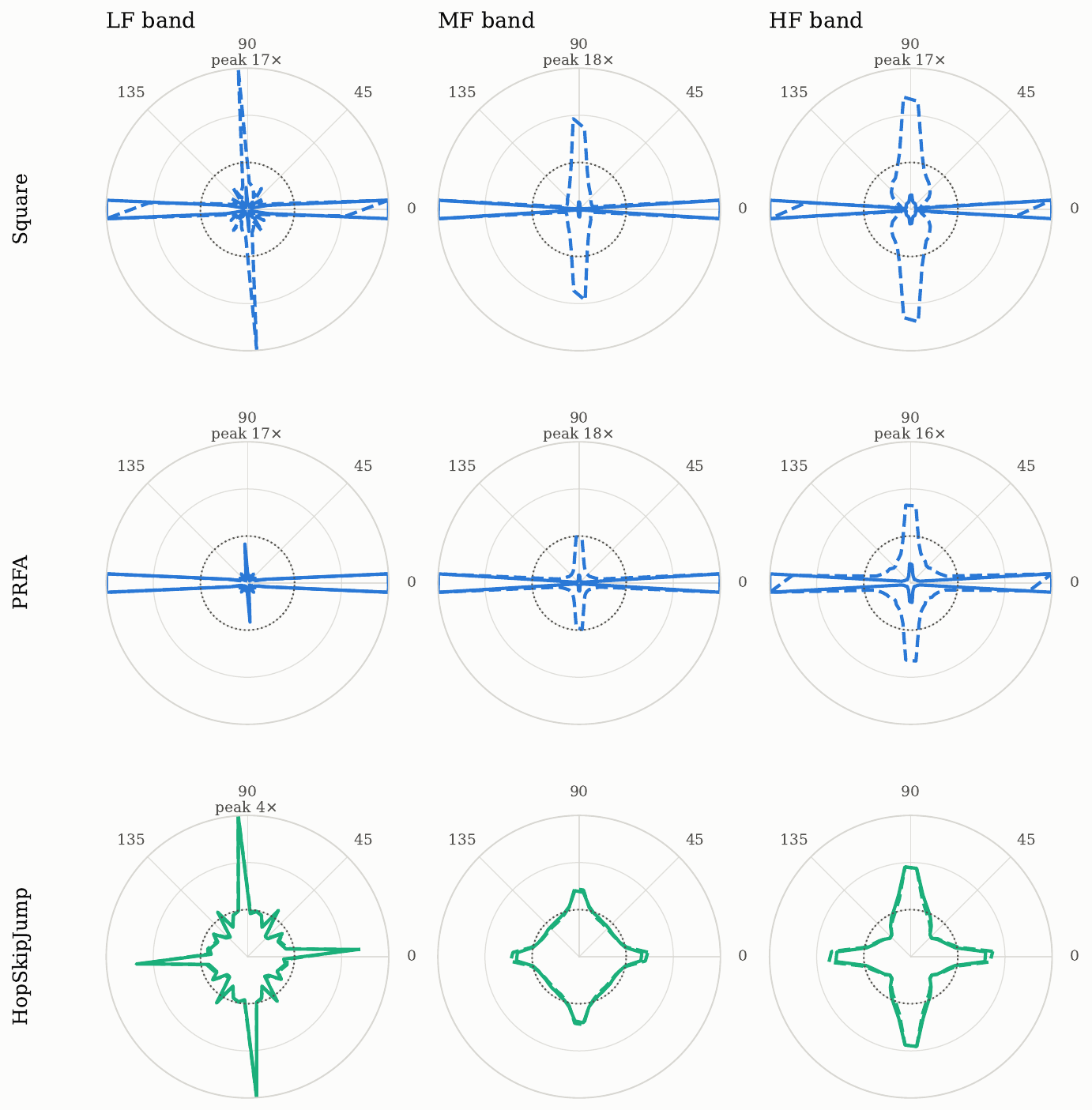}
\caption{Angular distribution of perturbation power for the query-based attacks,
normalised per condition so that an isotropic perturbation is the dotted unit
circle. Columns are the LF, MF and HF bands. The radial axis is clipped at
$3\times$ with the clipped peak annotated. Image-plane stripes appear
perpendicular in the Fourier domain.}
\label{fig:polar}
\end{figure}

\begin{figure}[!htbp]
\centering
\includegraphics[width=0.6\linewidth]{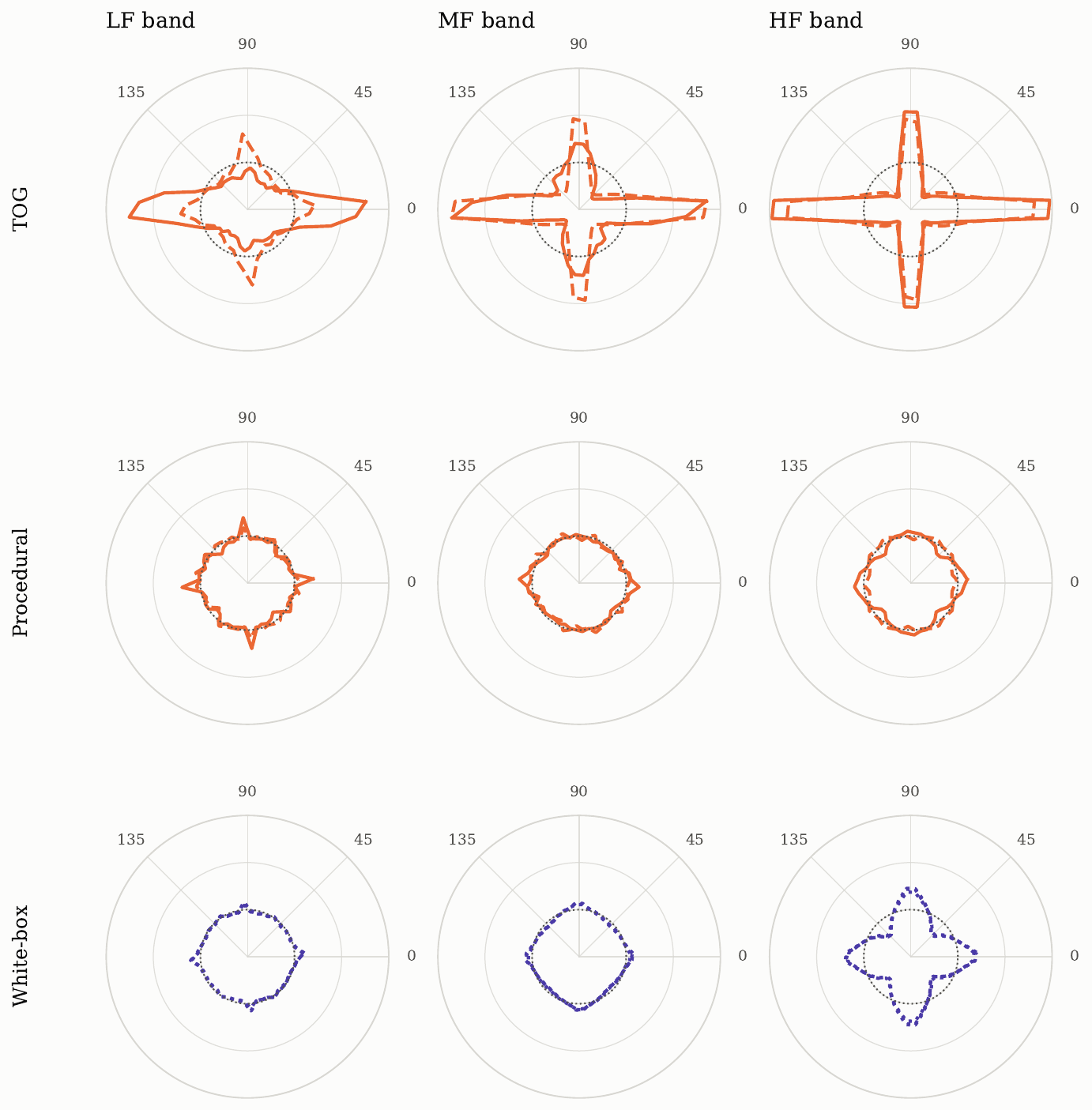}
\caption{The same view for the transfer-based attacks and the white-box
reference. Procedural noise is very nearly isotropic at both settings.}
\label{fig:polar_transfer}
\end{figure}

\begin{figure}[!htbp]
\centering
\includegraphics[width=0.75\linewidth]{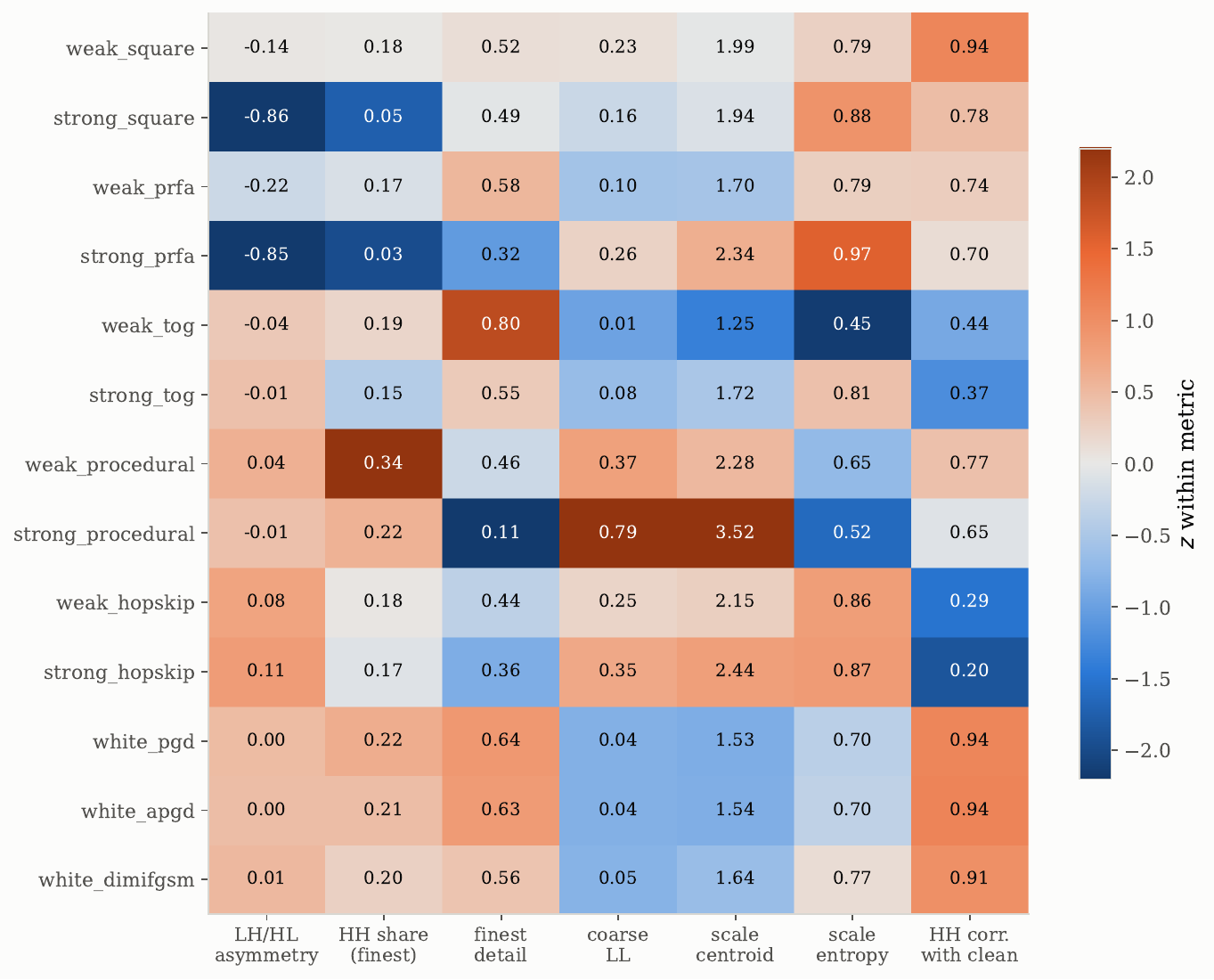}
\caption{Wavelet scale $\times$ orientation signature. Cell text is the raw
value. Colour is the $z$-score within each column, i.e.\ each metric standardised across conditions.}
\label{fig:wavelet}
\end{figure}

Table~\ref{tab:angular} and Figures~\ref{fig:polar} and~\ref{fig:polar_transfer} show that orientation separates the attacks more clearly than radial descriptors do.
The strong-labelled conditions of Square and PRFA place 8.5 and 7.4 times more energy on the horizontal and vertical axes than off them, consistent with their rectangle-based update mechanisms.
Procedural noise is approximately isotropic (axial ratio 0.20--0.26 and angular entropy 0.993--0.996, Figure~\ref{fig:polar_transfer}), which does not support the pre-specified hypothesis that the Gabor component would produce a directional signature.
The wavelet decomposition provides a consistent result: the LH/HL asymmetry at the finest level is $-0.857$ for strong Square and $-0.846$ for strong PRFA against $-0.012$ for strong procedural noise (Figure~\ref{fig:wavelet}).

\begin{table}[!htbp]
\centering
\caption{Angular fingerprint. Axial ratio is energy within $\pm10^\circ$ of the
horizontal or vertical axis divided by the remainder. Angular entropy is 1 for
no directional preference.}
\begin{tabular}{lccc}
\toprule
Condition & axial concentration & axial ratio & angular entropy \\
\midrule
weak\_square       & 0.409 & 1.178 & 0.789 \\
strong\_square     & 0.830 & \textbf{8.538} & 0.377 \\
weak\_prfa         & 0.358 & 1.633 & 0.768 \\
strong\_prfa       & 0.803 & \textbf{7.407} & 0.408 \\
weak\_tog          & 0.265 & 0.611 & 0.909 \\
strong\_tog        & 0.145 & 0.617 & 0.931 \\
weak\_procedural   & 0.030 & 0.199 & 0.996 \\
strong\_procedural & 0.031 & 0.262 & 0.993 \\
weak\_hopskip      & 0.134 & 0.506 & 0.946 \\
strong\_hopskip    & 0.134 & 0.513 & 0.946 \\
\midrule
white\_pgd         & 0.020 & 0.278 & 0.993 \\
white\_apgd        & 0.023 & 0.289 & 0.991 \\
white\_dimifgsm    & 0.025 & 0.285 & 0.992 \\
\bottomrule
\end{tabular}
\label{tab:angular}
\end{table}

\FloatBarrier
\subsection{Phase and Coherence}

High-frequency phase preservation $R_{\text{HF}}$ (1 means the clean image's high-frequency phase is unchanged) ranges from 0.963 for weak Square to 0.279 for strong HopSkipJump, whose high-frequency magnitude-squared coherence with the clean image also falls to 0.063.
HopSkipJump therefore exhibits the lowest high-frequency phase preservation and coherence among the evaluated attacks.
This may reflect its decision-based boundary-search procedure, which receives only a hard label, although the present analysis does not isolate the causal mechanism.

\subsection{Descriptor Discriminability}
\label{sec:discrim}

Table~\ref{tab:discrim} ranks the frequency descriptors by how well they separate the five black-box attacks, using two measures: $\epsilon^2$, the rank-based share of variance explained by attack identity in a Kruskal--Wallis test, and the \emph{worst} pairwise AUC over all ten attack pairs.
We report the minimum rather than the mean because a high mean AUC can conceal a single pair that the descriptor fails to separate. The table identifies this pair for each descriptor.

\begin{table}[!htbp]
\centering
\caption{Discriminability of frequency descriptors across the five black-box
attacks. AUC 0.5 means the named pair is indistinguishable on that descriptor.}
\begin{tabular}{lccl}
\toprule
Descriptor & $\epsilon^2$ & worst AUC & confused pair \\
\midrule
HF phase preservation $R_{\text{HF}}$ & \textbf{0.733} & 0.595 & hopskip / tog \\
angular entropy                        & \textbf{0.722} & 0.544 & prfa / square \\
HF coherence (MSC)                     & \textbf{0.717} & 0.593 & prfa / procedural \\
axial energy ratio                     & 0.692 & 0.568 & prfa / square \\
peak prominence                        & 0.591 & 0.588 & procedural / tog \\
axial concentration                    & 0.556 & 0.513 & prfa / square \\
autocorrelation peak ratio             & 0.490 & 0.531 & prfa / square \\
DWT coarse-approximation share         & 0.446 & 0.572 & hopskip / square \\
LF energy share                        & 0.343 & 0.519 & prfa / square \\
spectral flatness                      & 0.334 & 0.574 & hopskip / square \\
\bottomrule
\end{tabular}
\label{tab:discrim}
\end{table}

Spectral centroid and high-frequency share rank 20th and 21st of the 30 descriptors tested and therefore do not appear in Table~\ref{tab:discrim}.
The Friedman test on the common images gives the same ordering ($W=0.870$ for $R_{\text{HF}}$, $W=0.851$ for angular entropy).
Spectral centroid and high-frequency share therefore provide weaker discrimination between attacks than the orientation and phase descriptors in Table~\ref{tab:discrim}.
The pair most often confused is PRFA versus Square, which is consistent with both belonging to the score-based query family.

\subsection{Validation of Weak/Strong Distortion Labels}
\label{sec:strength}

\begin{figure}[!htbp]
\centering
\includegraphics[width=\linewidth]{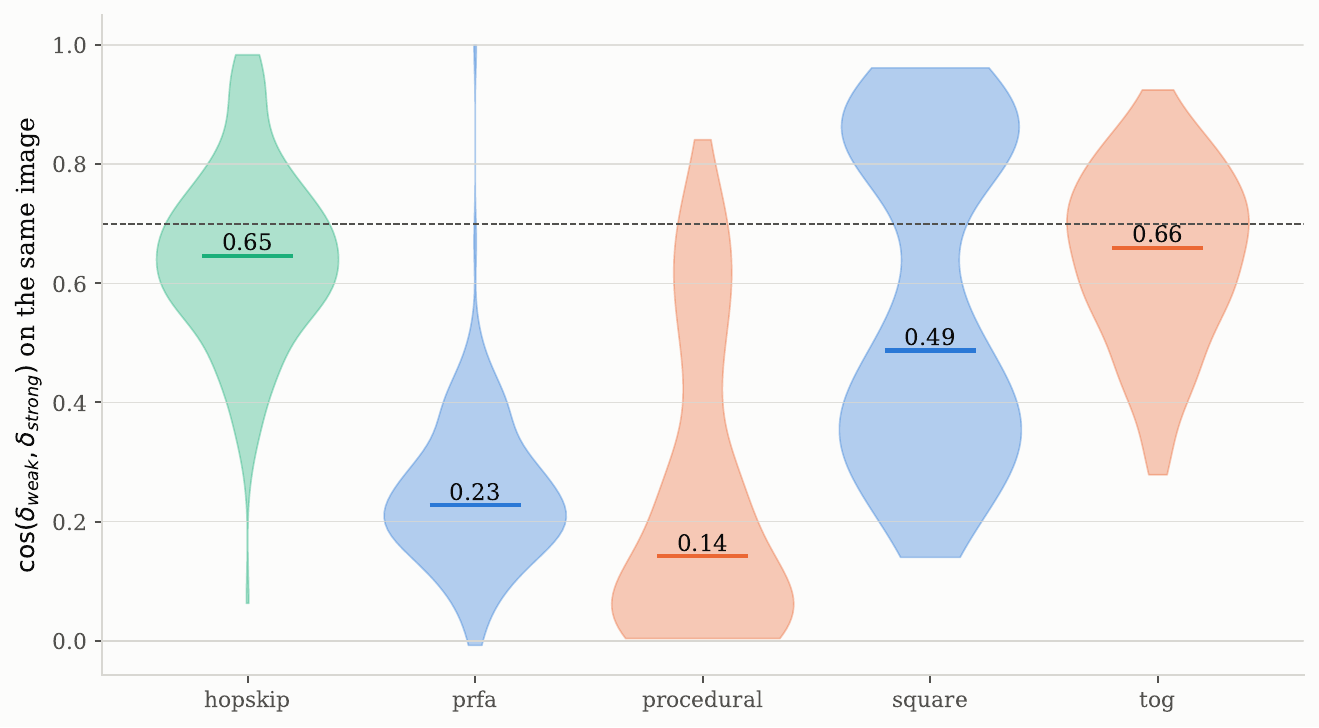}
\caption{Per-image cosine between the weak and strong perturbations of the same
attack on the same clean image. Above the dashed line the higher-distortion
condition scales the pattern of the lower-distortion one. Near zero the two
patterns differ.}
\label{fig:cosine}
\end{figure}

The pre-specified criterion requires RMSE and LPIPS to increase and SSIM to decrease, all with FDR-adjusted $p<0.05$.
All five pairs satisfy this criterion. The strong-labelled condition therefore has greater measured distortion in every attack (Table~\ref{tab:strength}).
However, the per-image cosine $\cos(\delta_{\text{weak}}, \delta_{\text{strong}})$ shows that the two conditions of a pair are related differently in different attacks.
For PRFA (0.228) and procedural noise (0.142) the perturbation \emph{pattern} is replaced rather than scaled.
TOG (0.660) and HopSkipJump (0.646) lie closer to the amplitude-scaling threshold of 0.7 but do not reach it, and are classified as mixed (Figure~\ref{fig:cosine}).
The weak and strong conditions of PRFA and procedural noise therefore do not represent two amplitude levels of the same perturbation.

\begin{table}[!htbp]
\centering
\caption{Distortion-label verification. Superiority is the per-image probability
that the strong-labelled condition is more distorted. All five pairs satisfy the
pre-specified criterion. Character: median cosine above 0.7 = amplitude scaling,
below 0.3 = pattern change, otherwise mixed.}
\begin{tabular}{lcccl}
\toprule
Attack & superiority & $\cos(\delta_w,\delta_s)$ & $\|\delta_s\|/\|\delta_w\|$ & character \\
\midrule
square      & 1.000 & 0.487 & 2.96 & mixed \\
tog         & 1.000 & 0.660 & 1.41 & mixed \\
prfa        & 0.998 & \textbf{0.228} & 3.17 & \textbf{pattern change} \\
procedural  & 0.951 & \textbf{0.142} & 2.74 & \textbf{pattern change} \\
hopskip     & 0.948 & 0.646 & 1.21 & mixed \\
\bottomrule
\end{tabular}
\label{tab:strength}
\end{table}

\subsection{Cross-Image Structural Similarity}

\begin{figure}[!htbp]
\centering
\includegraphics[width=\linewidth]{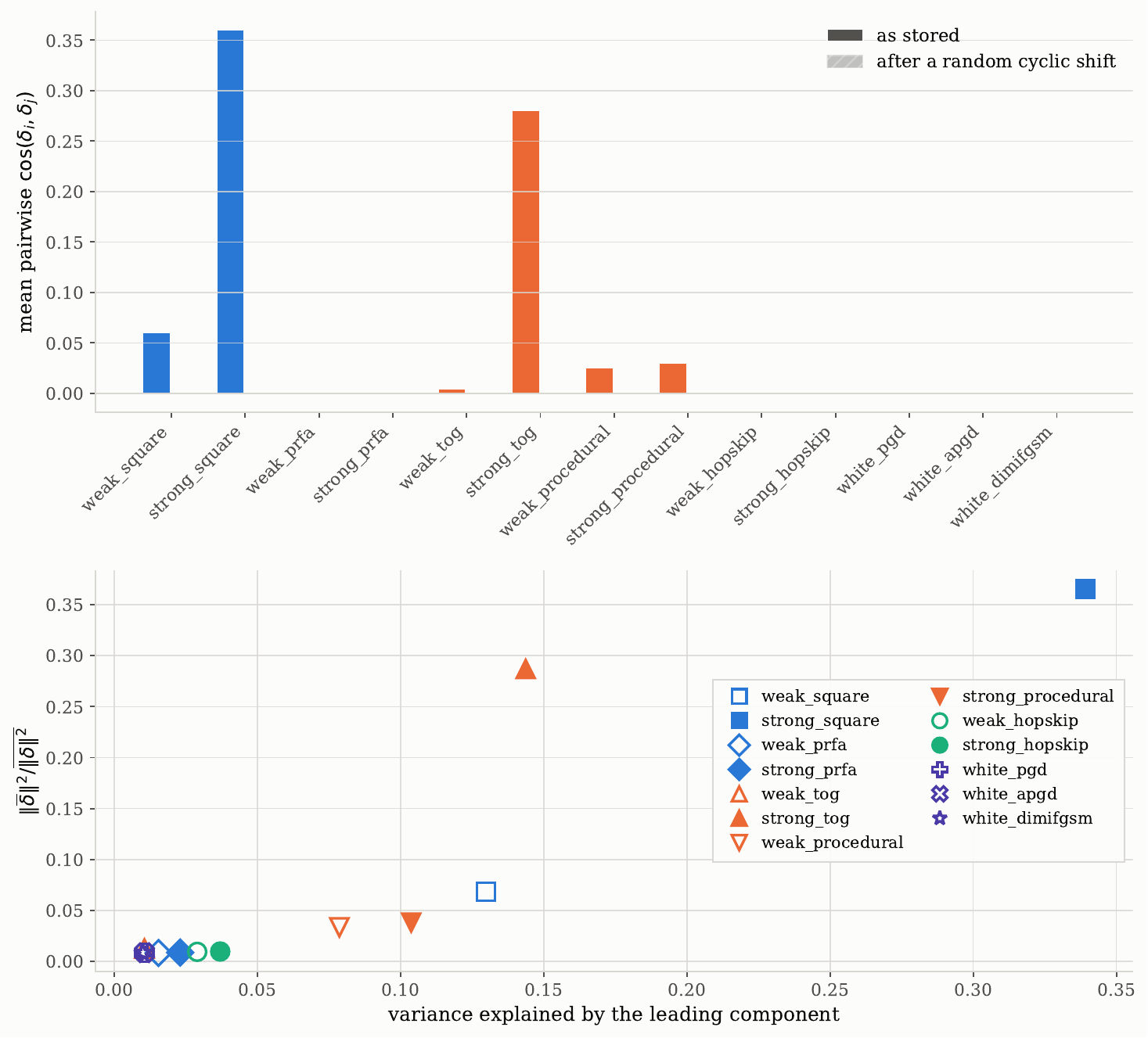}
\caption{Top: mean pairwise cosine between per-image perturbations, as stored
(solid) and after a random cyclic shift (hatched). A gap means the shared
pattern is anchored to pixel coordinates. Bottom: PCA concentration against
template energy share.}
\label{fig:universality}
\end{figure}

We decompose $\delta$ on a common $256\times256$ centre crop into a cross-image mean template and an image-specific residual, and report the template's share of the energy (Table~\ref{tab:universality} and Figure~\ref{fig:universality}).
A cyclic-shift control is included: if the shared component is anchored to pixel coordinates, a random cyclic shift of each perturbation should eliminate the cross-image similarity.
The results confirm this: in every condition, the cosine falls to approximately zero.

\begin{table}[!htbp]
\centering
\caption{Structural decomposition of $\delta$. Template share is
$\|\overline{\delta}\|^2 / \overline{\|\delta\|^2}$. The white-box attacks, which
are per-image by construction, define the floor at $\approx0.85\%$.}
\begin{tabular}{lccc}
\toprule
Condition & template share & $\overline{\cos(\delta_i,\delta_j)}$ & after random shift \\
\midrule
strong\_square     & \textbf{40.98\%} & $+0.360$ & $-0.001$ \\
strong\_tog        & \textbf{26.05\%} & $+0.281$ & $+0.000$ \\
weak\_square       & 6.77\% & $+0.061$ & $+0.000$ \\
strong\_procedural & 5.29\% & $+0.030$ & $-0.000$ \\
weak\_procedural   & 3.88\% & $+0.025$ & $+0.000$ \\
weak\_tog          & 1.12\% & $+0.004$ & $+0.000$ \\
hopskip (w/s)      & 0.96 / 0.97\% & $+0.001$ & $\pm0.000$ \\
prfa (w/s)         & 0.84 / 0.86\% & $-0.000$ & $+0.000$ \\
white (pgd / apgd / dimifgsm) & 0.85 / 0.85 / 0.85\% & $+0.000$ & $\pm0.000$ \\
\bottomrule
\end{tabular}
\label{tab:universality}
\end{table}

Procedural noise, nominally a universal perturbation family, has a template share of only 4 to 5\%, consistent with per-image generator seeds rather than a single shared pattern.
In contrast, strong Square, despite being a per-image query attack, has the largest template share of any condition.
Its radial spectrum also contains a reproducible ripple: the detrended ripples of two disjoint halves of the images have a correlation of 0.999, and the median-curve roughness (0.362) is close to the per-image roughness (0.397), indicating that the ripple occurs at the same normalized radii in every image.
We report this as an observation.
The images in this condition were generated separately and their generation settings were not available; we therefore do not propose a mechanism.

\subsection{Effect of JPEG Compression on Spectral Metrics}

\begin{figure}[!htbp]
\centering
\includegraphics[width=0.9\linewidth]{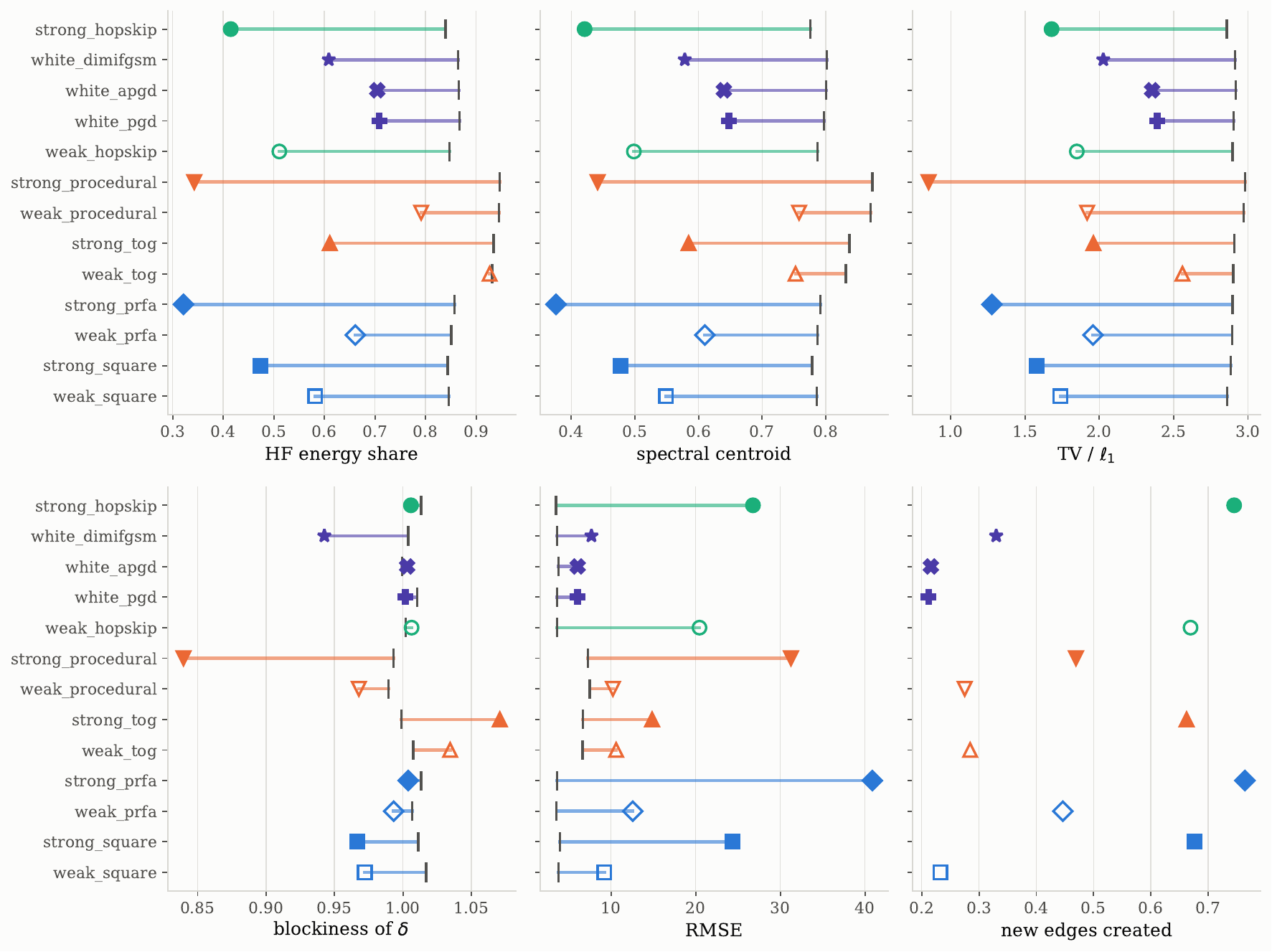}
\caption{Each condition's measured value against its own JPEG re-encoding floor
(vertical bar). The difference is attributable to the attack.}
\label{fig:floor}
\end{figure}

Table~\ref{tab:budget} decomposes measured energy into attack and codec contributions, and Figure~\ref{fig:floor} shows each metric against its own floor.
A ratio-valued statistic close to its codec floor does not necessarily indicate that the attack contribution is negligible: weak TOG has $\text{HF share}=0.927$ against a floor of $0.931$, yet 59\% of its energy is attributable to the attack, its HF-band SNR is $+4.4$\,dB, and subtracting the floor from its spectrum leaves the shape essentially unchanged ($0.672 \rightarrow 0.674$).
The only condition whose interpretation depends on the floor is weak procedural noise, whose HF-band SNR of $-4.8$\,dB is the only negative value and whose centroid moves from 0.446 to 0.298 once the floor is removed.
High-frequency statements about that condition must use floor-subtracted values.

\begin{table}[!htbp]
\centering
\caption{Energy budget and floor-subtracted spectrum. SNR is the attack-to-codec
power ratio within the HF band. The centroid in this table is the centroid of the
median radially averaged spectrum on $r\in[0,1]$, with each radius weighted by its
mean power. It is a different quantity from the per-image two-dimensional centroid of
Table~\ref{tab:radial}, which weights each radius by its total power, and the two
are not comparable across tables.}
\begin{tabular}{lccc}
\toprule
Condition & attack energy & HF SNR (dB) & RAPSD centroid raw $\rightarrow$ subtracted \\
\midrule
strong\_prfa       & 99.2\% & $+24.2$ & 0.073 $\rightarrow$ 0.073 \\
strong\_square     & 97.4\% & $+21.9$ & 0.128 $\rightarrow$ 0.127 \\
weak\_hopskip      & 96.6\% & $+21.3$ & 0.064 $\rightarrow$ 0.064 \\
strong\_procedural & 94.5\% & $+0.7$  & 0.099 $\rightarrow$ 0.090 \\
weak\_square       & 83.0\% & $+12.8$ & 0.113 $\rightarrow$ 0.110 \\
strong\_tog        & 80.5\% & $+6.1$  & 0.363 $\rightarrow$ 0.345 \\
weak\_tog          & 59.0\% & $+4.4$  & 0.672 $\rightarrow$ 0.674 \\
white\_pgd         & 62.4\% & $+9.2$  & 0.363 $\rightarrow$ 0.353 \\
\textbf{weak\_procedural} & \textbf{50.2\%} & $\mathbf{-4.8}$ & \textbf{0.446 $\rightarrow$ 0.298} \\
\bottomrule
\end{tabular}
\label{tab:budget}
\end{table}

We also tested whether coarse quantisation removes a weak perturbation's structure while leaving its energy, by scaling a known template across the observed amplitude range and encoding it with each real quantisation table.
At the amplitudes observed for TOG ($\delta$ RMS 11.5 and 15.1), 90\% and 92\% of the template's alignment is retained even under the coarse table. Quantisation therefore does not account for the difference in template share between weak and strong TOG (Table~\ref{tab:universality}).
Below an RMS of approximately 2, the behaviour changes substantially.
Alignment falls to 0.57 at RMS 2 and 0.37 at RMS 1 under the coarse table, while stored energy \emph{exceeds} the intended energy, because a sub-step perturbation shifts coefficients by a full quantisation step in an arbitrary direction.
Stealth-oriented attacks operating in that regime would be reshaped by storage rather than merely attenuated.

\subsection{Spatial Placement}

\begin{figure}[!htbp]
\centering
\includegraphics[width=\linewidth]{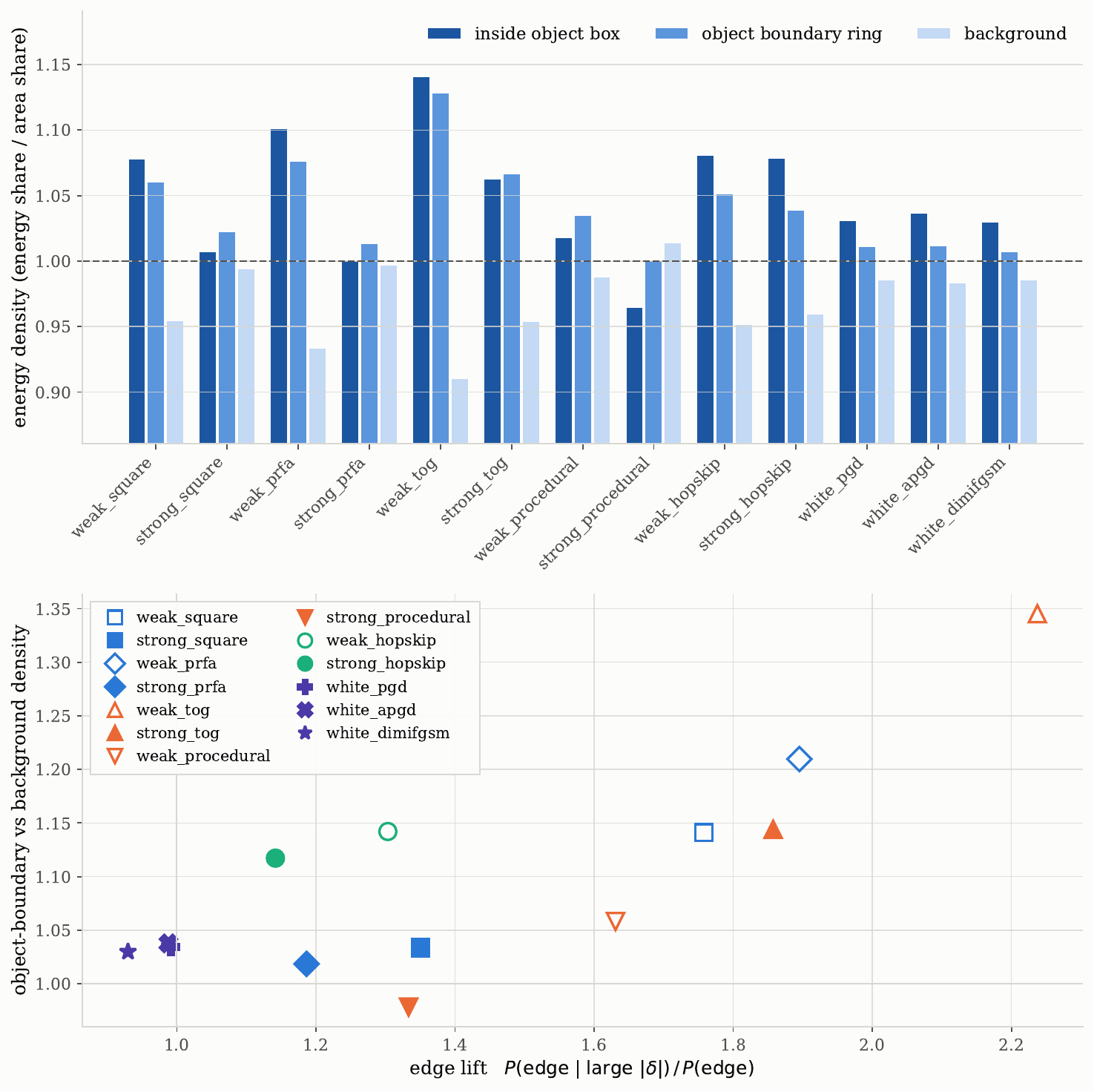}
\caption{Top: perturbation energy density inside object boxes, in a boundary
ring, and in the background. A value of 1.0 means the region is attacked exactly in
proportion to its area. Bottom: edge lift against boundary preference.}
\label{fig:edge}
\end{figure}

Figure~\ref{fig:edge} reports edge lift and object-conditioned energy densities.
The spatial effects are modest. For weak PRFA, the boundary-ring density is 1.08, compared with a background density of 0.93 (median per-image ratio 1.21), in the direction predicted by PRFA's contour-restricted search~\cite{liang2022parallel}, but the same contrast is essentially absent in the strong-labelled condition (1.01 versus 1.00), consistent with the pattern-replacement result of Section~\ref{sec:strength}.

\section{Discussion}

The main result is that spectral centroid and high-frequency energy share provide limited discrimination among the evaluated attacks. The common characterization of adversarial perturbations as high-frequency noise~\cite{guo2017countering, xie2017mitigating} does not distinguish these attacks from one another. Both statistics rank below every descriptor in Table~\ref{tab:discrim} (Section~\ref{sec:discrim}).
Within each pair, the lower-distortion condition also carries the greater relative concentration of high-frequency energy, so high-frequency suppression would preferentially target the spectral profiles of the lower-distortion conditions.

The angular results are consistent with the update geometry of Square and PRFA.
Both attacks build perturbations from axis-aligned rectangles, and this structure persists in the final image as an 8.5$\times$ and 7.4$\times$ concentration of spectral energy on the cardinal axes.
The same structure appears as vertical striping in Figure~\ref{fig:exemplars} and as the wavelet LH/HL asymmetry.
Procedural noise, despite its Gabor component, is isotropic and therefore does not support the pre-specified hypothesis of a directional signature.

The structural decomposition indicates that cross-image reuse is reflected more clearly in structural similarity than in frequency statistics.
The two conditions with a substantial reused template, strong TOG at 26\% and strong Square at 41\%, do not correspond directly to the transfer/query taxonomy, and the two nominally universal procedural conditions carry almost none.
Template reuse and the conventional taxonomy therefore group the evaluated conditions differently.

\section{Limitations}

The five evaluated attacks do not constitute a statistically representative sample of adversarial attacks, so any family-level statement rests on one or two members and is labeled exploratory throughout.
All conditions are stored as JPEG.
The codec contribution is quantified per condition and per band, but what a lossless pipeline would have produced cannot be recovered.
The generation parameters for Square, PRFA, and HopSkipJump were not available, so the analysis covers only properties measurable from the stored image pairs and cannot relate spectral properties to query budgets or step sizes.
Two descriptors proved uninformative as implemented and are excluded from all conclusions.
The dominant autocorrelation period is pinned at the minimum tested lag for 93--99\% of images, indicating no genuine secondary peak, and the connected-component count conflates a few large regions with many regions below the area threshold.
Finally, this paper does not evaluate attack success rate.
Perceptual distortion and attack effectiveness are distinct quantities, and only the former is measured here.

\section{Conclusion}

We characterized the signal properties that distinguish five black-box
adversarial attacks on object detection using 12{,}500 image pairs. All
descriptors were validated against synthetic perturbations with known
properties and compared against a per-setting codec noise floor. Our results
show that the radial frequency band is a weak discriminator. Orientation
anisotropy and high-frequency phase preservation separate the attacks
substantially better, and for every attack, the setting with lower measured
distortion contains more high-frequency content. Decomposing each perturbation
into a shared template and an image-specific residual yields a grouping that
does not follow the conventional transfer-based and query-based taxonomy. The per-image cosine between the two settings of each attack also showed that, for PRFA and procedural noise, the two settings differ in perturbation pattern and not only in amplitude. We recommend that frequency-based
characterizations of adversarial perturbations be accompanied by orientation
and phase analysis, a storage noise floor, and metric validation on synthetic
perturbations. In our study, each of these three components changed at least
one conclusion.

\bibliographystyle{ieeetr}
\bibliography{references}

\end{document}